# *FIWARE-Based Internet of Robotic Things (IoRT) Platform for Secure, Scalable, and Remote Clinical Monitoring of Neurodegenerative Patients*

Ivana Ragusa
*Department of Industrial Engineering*
*University of Florence*
Florence, Italy
ivana.ragusa@unifi.it

Pasquale Vitale
*Engineering Spa*
Torre Annunziata (NA),Italy
pasquale.vitale@eng.it

Lorenzo Rettori
*Department of Industrial Engineering*
*University of Florence*
Florence, Italy
lorenzo.rettori@unifi.it

Laura Fiorini
*Department of Industrial Engineering*
*University of Florence*
Florence, Italy
laura.fiorini@unifi.it

Antonio Ferritto
*CoRobotics Srl*
Pisa, Italy
*antonio.ferritto@corobotics.eu*

Stefania D’Agostini
*Engineering Spa*
Roma , Italy
Stefania.dagostini@eng.it

Manuele Bonaccorsi
*CoRobotics Srl*
Pisa, Italy
m.bonaccorsi@corobotics.eu

Erika Rovini
*Department of Industrial Engineering*
*University of Florence*
Florence, Italy
erika.rovini@unifi.it

Filippo Cavallo
*Department of Industrial Engineering*
*University of Florence*
Florence, Italy
filippo.cavallo@unifi.it

**The increasing prevalence of neurodegenerative diseases and the aging population demand innovative solutions for continuous patient monitoring and remote healthcare. This paper presents a FIWARE-based Internet of Robotic Things (IoRT) platform designed to enhance real-time patient monitoring, system interoperability, and data security. The proposed architecture integrates wearable sensors, telepresence robotics, and gesture recognition technologies within a modular, scalable, and privacy-preserving framework. The system leverages edge computing and event-driven communication to minimize latency, optimize bandwidth usage, and ensure efficient data exchange across heterogeneous medical devices. A series of virtual simulations replicating real-world healthcare scenarios were conducted to evaluate system performance, measuring key indicators such as latency, data retrieval efficiency, and scalability under stress conditions. Results demonstrate the platform’s ability to support real-time monitoring with low latency and high reliability; however, performance degradation was observed under extreme workloads, indicating the need for further optimization. Future work will focus on enhancing scalability, integrating AI-driven predictive analytics, and deploying the platform in assisted living environments to validate its long-term usability and clinical impact.**

**Keywords—FIWARE, Internet of Robotic Things (IoRT), remote monitoring, real-time systems, telemedicine, neurodegenerative diseases.**

## I. INTRODUCTION

### *A. Background and Motivation*

The global aging population and the rising prevalence of neurodegenerative diseases, such as Parkinson’s and Alzheimer’s, are among the most pressing healthcare challenges of the coming decades. Neurological disorders are already the leading cause of cognitive and physical disability worldwide, affecting approximately 15% of the global population [1]. This demographic shift is expected to increase the burden on healthcare infrastructures, creating a growing need for continuous patient monitoring, remote rehabilitation, and personalized assistive solutions [2]. Traditional healthcare models that rely on in-person consultation and facility-based care, are becoming progressively unable to address the long-term needs of older adults and chronically ill patients [3].

Technology-driven approaches, particularly the Internet of Robotic Things (IoRT), offer promising solutions to improve care delivery by enabling real-time patient monitoring, automated assistance, and seamless integration of robotic systems with healthcare networks. IoRT integrates robotics, Internet of Things (IoT), and artificial intelligence (AI) to enable autonomous, real-time sensing, decision-making, and communication [4]. The adoption of smart applications for older adults care, post-stroke rehabilitation, and remote patient monitoring has accelerated, particularly following the COVID-19 pandemic. Social distancing measures highlighted the critical role of digital health solutions, leading to widespread adoption and further technological advancements [5]. Remote health monitoring systems, particularly those leveraging on IoT and IoRT, have shown substantial benefits, including early detection of health deterioration, improved chronic disease management, and enhanced rehabilitation processes [6]. These advancements not only improve healthcare outcomes but also contribute to significant cost reductions, particularly benefiting older adults and chronic patients requiring continuous monitoring and timely interventions [7], [8].

### *B. Limitations*

Despite its potential in enhancing healthcare and independent living, IoRT healthcare applications face several technical and operational barriers, limiting widespread adoption. A recent comprehensive review by Sandhu et al. [3], along with

**Acknowledgment**: This project has received funding from the European Union’s Horizon 2020 Research and Innovation Program under Grant Agreement No 857188.

related works [9], [10], [11], critically analyzed various IoRT applications across different healthcare domains, identifying key challenges including:

- *Lack of interoperability*: data collected from different IoRT devices lacks a unified framework for integration. This complicates the effective coordination of patient care, particularly for those requiring long-term and multi-specialty medical attention.
- *Real-time monitoring bottlenecks*: many systems rely on cloud-based data processing, which increases latency, overloads network resources, and introduces privacy risks [9], [10].
- *Security and ethical concerns*: many IoRT platforms lack full compliance with privacy regulations, despite efforts to implement encryption and pseudonymization [11].

These challenges were further observed in the Horizon 2020 Pharaon project (GA 857188), a large-scale pilot study focused on promoting independent and active aging through integrated and customizable interoperable open platforms. The project conducted six pilot studies across five European countries. In the Italian pilot, the key user needs were identified by interviewed older adults (i.e. monitoring health and participating in social activities promote social connections) [12]. From a technological perspective, those needs were addressed through the integration of sensors, platform and telepresence robot (Ohmni robot) [13]. However, during the deployment of the telepresence scenario, additional technical challenges emerged, including:

- *Failure to generate real-time feedback* due to security and infrastructure constraints.
- *Limited integration of rehabilitation monitoring tools*, preventing patient health assessments.
- *Necessity to activate the call from the “young” older adults to their caregivers.*

These findings underscore the need for an optimized, real-time, and privacy-preserving IoRT framework to improve patient outcomes while maintaining security and efficiency.

## *C. Our contribution*

Building on these challenges, we expanded the services introduced in the Italian pilot with the aim of enhancing real-time patient monitoring, system interoperability, and data security. In this work, we present a FIWARE-based IoRT architecture (Fig. 1), developed during Pharaon project.

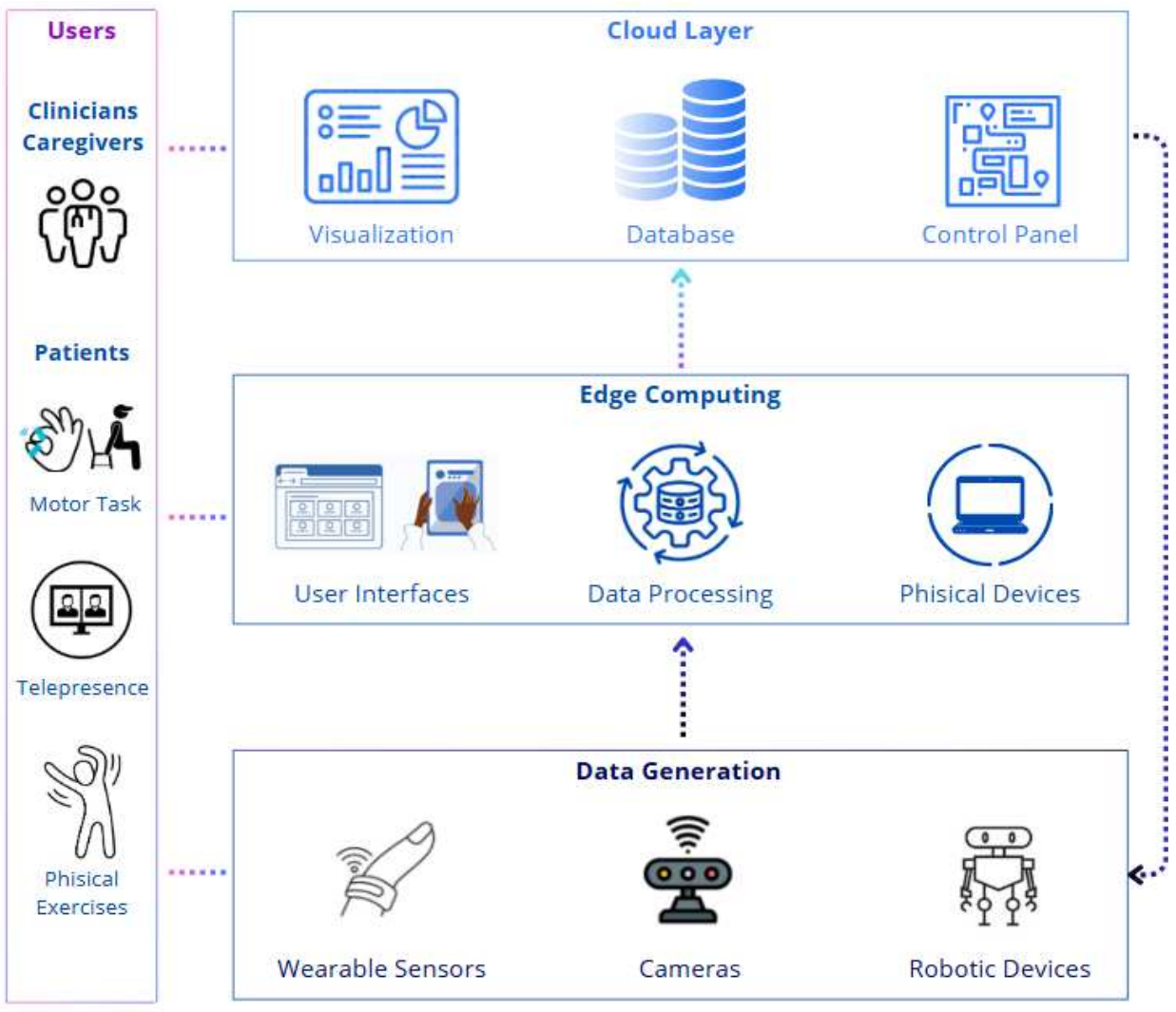

*Fig. 1 Architecture overview*

Our open-source based solution, integrating FIWARE tools, Keycloak and a monitoring and control *React* interface enables secure, scalable, and structured data exchange between heterogeneous IoRT devices.

### *1) Key Contributions*

The proposed system addresses the lack of a unified integration framework, real-time data processing bottlenecks, and security concerns by integrating pre-validated healthcare modules into a cohesive FIWARE-driven ecosystem, which offers:

A. *Scalable & Interoperable Architecture:* This layer enables standardized communication between heterogeneous medical and robotic devices ensuring real-time data exchange and modular integration through a microservices-based approach.

B. *Real-Time Adaptive Monitoring and Control*: This layer facilitates remote continuous patient monitoring and robotic control by efficiently synchronizing contextual data with front-end applications.

C. *Enhanced Security & Privacy*: Authentication and access control mechanisms ensure secure interactions between system components, while patient profiling and data pseudonymization, ensure compliance with privacy regulations.

Section II explores how these components facilitate interoperability, real-time data processing, and secure data exchange.

Table I presents a comparative overview of recent IoRT platforms and projects discussed in literature.

TABLE I. IoRT Platform Comparative Overview

| *Ref* | *Real-Time Capability* | *Scalability* | *Security* | *Interoperability* |
| --- | --- | --- | --- | --- |
| [7] | **YES**<br>Transmission/User data protocol + WebSocket | **MODERATE**<br>Limited horizontal scaling | **PARTIAL**<br>Lack of RBAC* or Audit / logging | **BASIC**<br>Lack of integration standards (e.g., NGSI**) |
| [11] | **PARTIAL**<br>Limited synchronous interaction | **HIGH**<br>Fully distributed Edge of Things architecture | **HIGH**<br>Blockchain, smart contracts, traceable access logs | **LIMITED**<br>No clear adoption of standardized protocols |
| [6] | **LIMITED**<br>Lack of continuous streaming or low-latency operation | **MODERATE**<br>Modular and extensible, but not validated at scale | **NOT SPECIFIED**<br>no detailed mechanism | **LOW**<br>No clear adoption of standardized protocols |
| This | **YES**<br>(edge-cloud balance + WebSocket + HTTP for low-latency) | **HIGH**<br>Microservices-based and FIWARE Context Broker | **HIGH**<br>Multilayer mechanism | **HIGH**<br>NGSI-standard + FIWARE ecosystem |

*Role Based Access Control
** Next Generation Service Interface

### *2) Validation*

To validate the proposed FIWARE-based IoRT system, we conducted a virtual real-time simulation replicating a home-based frail older adult monitoring scenario. The simulation integrated:

- *Inertial measurement unit(IMU)-based motion tracking for real-time analysis module* [14]
- *Telepresence robotics for remote patient interaction module* [15]

- *Gesture recognition modules for cognitive and motor function assessment* [16].

In this setup, data pre-processed by specific algorithm at edge level was transmitted to the platform to evaluate latency, system responsiveness, and event propagation efficiency under realistic conditions.

To further validate its practical applicability, we also integrated stress-load experiments in this study, highlighting how the platform performs over extended simulation windows.

## II. PROPOSED FIWARE-BASED IORT PLATFORM

The proposed FIWARE-Based IoRT system enables seamless integration of diverse medical and robotic devices by treating them as customized IoT entities, following the *Orion Context Broker* paradigm.

Devices interact with Orion through RESTful APIs, periodically updating their contextual state or subscribing to relevant changes. Integration is achieved by defining entities and subscriptions, allowing Orion to manage real-time data flow and event-driven notifications. Access control is enforced by Keycloak IAM, with a Security Adapter authorizing API interactions before entities are created or modified. Given that the system processes and serializes pre-extracted features, HTTP-based communication is sufficient for managing and exchanging context information. Additionally, *MongoDB* stores entity states, while structured data models remain lightweight and easily adaptable within the React application, ensuring flexibility across different IoRT scenarios. The following sections provide a detailed explanation of components illustrated in Fig. 2.

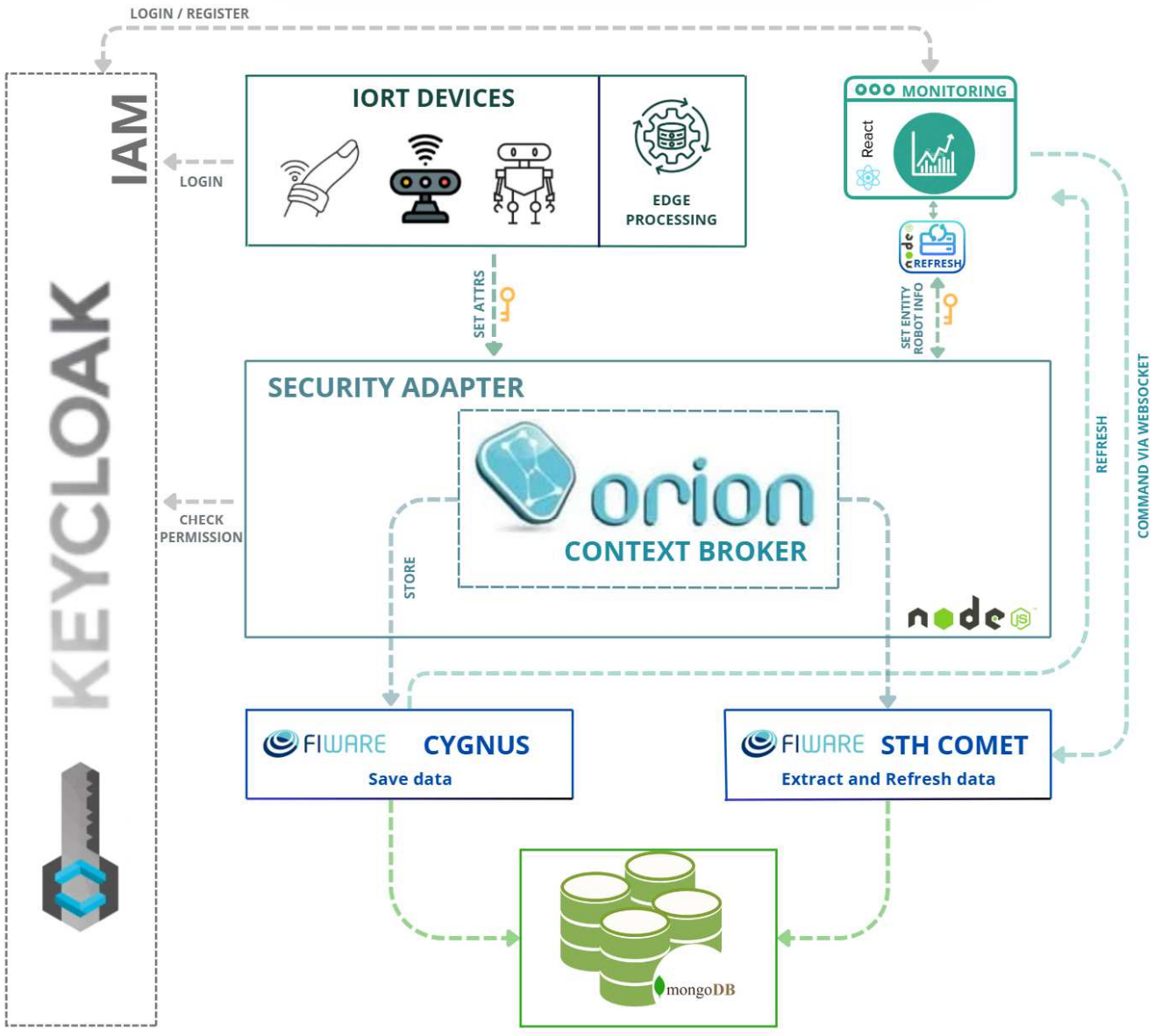

*Fig. 2 Architecture components*

### *A. Scalable & Interoperable Architecture*

Ensuring interoperability in IoRT healthcare is challenging due to device diversity, data formats, and protocols. The Orion Context Broker, implementing *Next Generation Service Interface* (NGSI) standardizes context data management and exchange across devices. However, Orion does not establish direct connections with devices; instead, interactions are facilitated through RESTful APIs, ensuring structured and secure communication.

To enable seamless and controlled integration, the system incorporates a Security Adapter, developed by one of the authors, acting as an intermediary between sensors, robotic systems, and Orion. The Security Adapter retrieves authentication and authorization policies from Keycloak IAM, enforcing *role-based access control* (RBAC) before permitting interactions with Orion. Additionally, it exposes dedicated APIs, allowing devices to securely transmit and receive contextual data while ensuring compliance with predefined security policies. Through this architecture, medical and robotic devices publish sensor readings as context entities, making real-time data instantly accessible to subscribed applications via Orion’s event-driven model. This mechanism minimizes redundant queries and network congestion by propagating critical health data efficiently. For instance, if a telepresence robot detects a patient fall, Orion triggers an event notification to subscribed applications, enabling immediate intervention while optimizing computational efficiency.

The system’s microservices-based architecture, deployed via Docker Compose, allows seamless integration of additional IoT devices, robotic systems, and clinical applications. Data persistence is managed through *STH-Comet* (short-term historical data) and *Cygnus* (long-term structured storage), ensuring compatibility with external healthcare services and data repositories. Additionally, efforts are underway to adapt the application for Kubernetes (K8s) deployment, enhancing scalability, fault tolerance, and orchestration capabilities. The core architecture is already structured for Kubernetes integration; however, further validation and optimizations are required to ensure seamless migration and efficient resource management within containerized environments.

### *B. Real-Time Adaptive Monitoring and Control*

The proposed FIWARE-based IoRT platform enables low-latency data transmission, adaptive monitoring, and efficient event processing supporting remote patient monitoring across multiple locations and allowing clinicians to track real-time data updates and historical trends without physical presence.

Unlike traditional cloud-centric architectures, the system employs a distributed processing model, balancing computational workloads between edge nodes, where data is processed, and cloud services, where data is serialized, stored, and made accessible according to user profiling. The architecture is designed to process pre-filtered, clinically relevant features, extracted via specialized algorithms at the edge before being transmitted to the platform. This approach reduces network congestion and minimizes response time, ensuring that only relevant health metrics reach Orion, where event-driven notifications propagate real-time updates to subscribed healthcare applications.

#### *1) Communication Framework for Real-Time Data Exchange*

The system incorporates a Node.js-based Refresh Server, which bridges event-driven updates from Orion to the React-based front-end, via WebSocket connections. This infrastructure establishes a low-latency data pipeline, ensuring seamless synchronization between IoRT devices, robotic systems, and the monitoring interface.

The communication model consists of the following layers:

- *Network Interface* – Implements bidirectional WebSocket communication for real-time command transmission to robotic systems, along with standard HTTP-based REST API requests for data updates.
- *WebSocket Interface*: Used exclusively for remote control of robotic systems, managing commands such as navigation, charging, and stop actions. This layer also enables periodic heartbeat monitoring (isAlive) to verify device connectivity.
- *Web Service Interface*: RESTful APIs manage sensor data retrieval, historical records, and robot status updates, ensuring clinicians can access patient and system data in near real-time.

To support historical trend analysis, the system integrates *STH-Comet*, which stores short-term aggregated data, and *Cygnus*, which ensures structured long-term data persistence in *MongoDB*. These components provide essential insights into time-series data, allowing medical personnel to track patient progress over time directly through the React-based UI.

#### *2) Data Flow Mechanism*

The real-time monitoring system follows a hybrid event-processing model, ensuring continuous data synchronization across all components:

1. *Orion Event Capture* – The Security Adapter retrieves context updates from Orion via REST API (/notify endpoint) and forwards relevant data to subscribed applications.
2. *REST API-Based Data Updates* – IoRT devices send periodic updates (motion tracking, robot status, temperature, etc.) to Orion through standard RESTful API calls.
3. *WebSocket-Based Robot Control* – The WebSocket channel is used for robotic commands and continuous device health checks, where the robot responds with ‘OK/KO’ messages.
4. *Historical Data Visualization* – Clinicians can fetch past patient data using REST API requests managed through STH-Comet and Cygnus.
5. *File Upload and Media Management* – Background images or reference files can be uploaded securely to assist in robotic operations.

### *C. Security and Privacy-Preserving Data Exchange*

Ensuring data security and patient privacy is a fundamental requirement in IoRT healthcare applications. The proposed FIWARE-based platform integrates multi-layered security mechanisms, enforcing authentication, access control, and regulatory compliance through a three-tier security model:

#### *1) Authentication and Access Control with Keycloak*

The system employs Keycloak Identity and Access Management (IAM) as a centralized authentication and authorization framework, ensuring that only authorized users and devices can access healthcare data and system resources. Keycloak enforces:

- *OAuth2-based authentication*, ensuring secure access control for registered users and IoRT devices.
- *Role-Based Access Control* (RBAC), restricting access based on predefined user roles (e.g., physicians, caregivers, patients).
- *Federated authentication*, enabling seamless integration with hospital identity management systems to provide *Single Sign-On* (SSO) across healthcare applications.

Upon login, users receive a *JSON Web Token* (JWT), which is validated against Keycloak's authorization server before granting access to Orion and other system components. The 15-second expiration ensures continuous validation but can be extended for clinical applications requiring longer sessions. This mechanism ensures authenticated API interactions, preventing unauthorized access attempts.

#### *2) Orion Security Adapter (by ENG): Enforcing Fine-Grained API Access Control*

To protect API endpoints and ensure that only authorized users can access context data, the system employs the Orion Security Adapter, which enforces context-aware security policies to:

- *Restrict data retrieval and modification* to authorized healthcare personnel.
- *Define group-based permissions*, ensuring that only assigned medical teams can access specific patient records.
- *Implement fine-grained access control policies*, preventing unauthorized API calls to Orion Context Broker.

This policy-based access control mechanism guarantees that patient-sensitive data remains confidential while enabling secure data sharing across healthcare teams.

#### *3) Compliance with Privacy Regulations*

Given the sensitive nature of healthcare data, the system is designed to comply with global privacy regulations, ensuring:

- *Data minimization*, where only essential patient information is stored, reducing the risk of exposure.
- *Audit logging*, tracking every access and modification of patient data for security auditing and forensic analysis.
- *Data anonymization and encryption*, preventing unauthorized disclosure of personally identifiable information (PII) while ensuring secure data transmission.

The system secures API communications using TLS encryption, ensuring data integrity and confidentiality. The containerized deployment with Docker Compose provides isolation and scalability, enabling security components to adapt dynamically to healthcare environments.

## III. PERFORMANCE EVALUATION

As a first step toward real-world deployment, we conducted system evaluation through simulated scenarios, allowing for reproducible and systematic Key Performance Indicators (KPI) assessment under diverse conditions before transitioning to real-world validation. A two-phase experimental approach assessed performance, scalability, and reliability, distinguishing real-world operations from stress testing and providing a comprehensive assessment of the platform’s capabilities. System monitoring was conducted using Docker Desktop Analyzer and Python libraries. The platform ran on a FIWARE Lab cloud VM with Ubuntu 22.04 (4 vCPUs, 8GB RAM).

### *A. Scenario-Based Performance Evaluation*

The first experimental phase aimed to assess system performance under a realistic simulated scenario, replicating earlier laboratory observations and trials conducted on the platform. This experiment involved three virtual entities:

1. Wearable Sensor-Based Monitoring: an IMU sensor simulated motion [14].
2. Robot-Assisted Remote Care: the robot autonomously navigated to a patient’s location, position, CPU temperature, and robot status [15].
3. Camera-Based Motion Analysis: the RGB-D camera processed movement data at the edge and transmitted real-time motion notifications [16].

By reproducing real-world device interactions within the system, we systematically analyzed latency, historical data retrieval time, and CPU utilization while ensuring controlled test conditions, we run the simulation for each device entity five times calculating the following metrics for each request (Table II).

TABLE II. SCENARIO BASED METRICS AND TESTS

| *Metric* | *Method* | *Test Setup* |
| --- | --- | --- |
| Latency (s) | time.time() in Python request/response | **Data sending:**<br>- Sensors: 3 motor task features (float) every 10-15s (10 runs)<br>- Camera: 1 exercise type (string) + 1 duration (float) every 20-25s (10 runs)<br>- Robot: coordinates (array) + battery and temperature (float) + 1 status (string) every 1s (35 runs) |
| Jitter (s) | Standard deviation of latency values | |
| Packet Loss (%) | (failed successful requests / total requests) * 100 | |
| Data Retrieval Time (s) | time.time() in Python request/response | Querying last month's stored data at each received data packet |
| CPU Utilization (%) | Docker desktop monitor (Security adapter performance) | Measured continuously across all test phases |

Performance evaluation metrics and testing methodology in the simulated real-world scenario.

## *B. Scalability, Authentication and Stress Testing*

The second phase involved a series of stress tests designed to evaluate the platform’s performance under high-demanding conditions (Table III).

TABLE III. STRESS METRIC AND TESTS

| *Metric* | *Method* | *Tests* |
| --- | --- | --- |
| Throughput (req/sec) | Total requests / test duration | Python script with incremental workloads: requests over 10-second intervals |
| Packet Loss (%) | (failed requests / total requests) * 100 | |
| CPU Utilization (%) | Docker desktop monitor (Security adapter performance) | Measured continuously throughout the stress tests |
| Authentication Latency (ms) | time.time() in Python request/response | 50 authentication requests in 10-second user sessions |
| Token Expiration and Failed Refresh (%) | Failed requests due to expired tokens / Total requests * 100 | Send data for 750s to monitor token expiration |
| Token Refresh Success Rate (%) | Token refresh attempts / Failed requests due to expired tokens * 100 | Evaluates token renewal efficiency under load |

This included high-frequency data reception, concurrent authentication requests, and multiple simultaneous user interactions. By simulating a high-load environment, the objective was to assess system responsiveness, throughput, and security handling mechanisms in large-scale deployments.

## *C. Results*

In the first phase, we simulated a home live-assisted scenario five times using the described modules to compute the metrics in Table II. The average latency for the different entities was as follows:

- Wearable Sensors: 0.129 s (frequency: 4.8 requests per minute, jitter: 0.180 s)
- Camera Module: 0.146 s (frequency: 3 requests per minute, jitter: 0.042 s)
- Robotic System: 0.152 s (frequency: 60 requests per minute, jitter: 0.024 s)

Historical data retrieval from the previous month returned an average latency of 0.26 s ± 0.05 s for sensor data and 0.1 s ± 0.003 s for camera data.

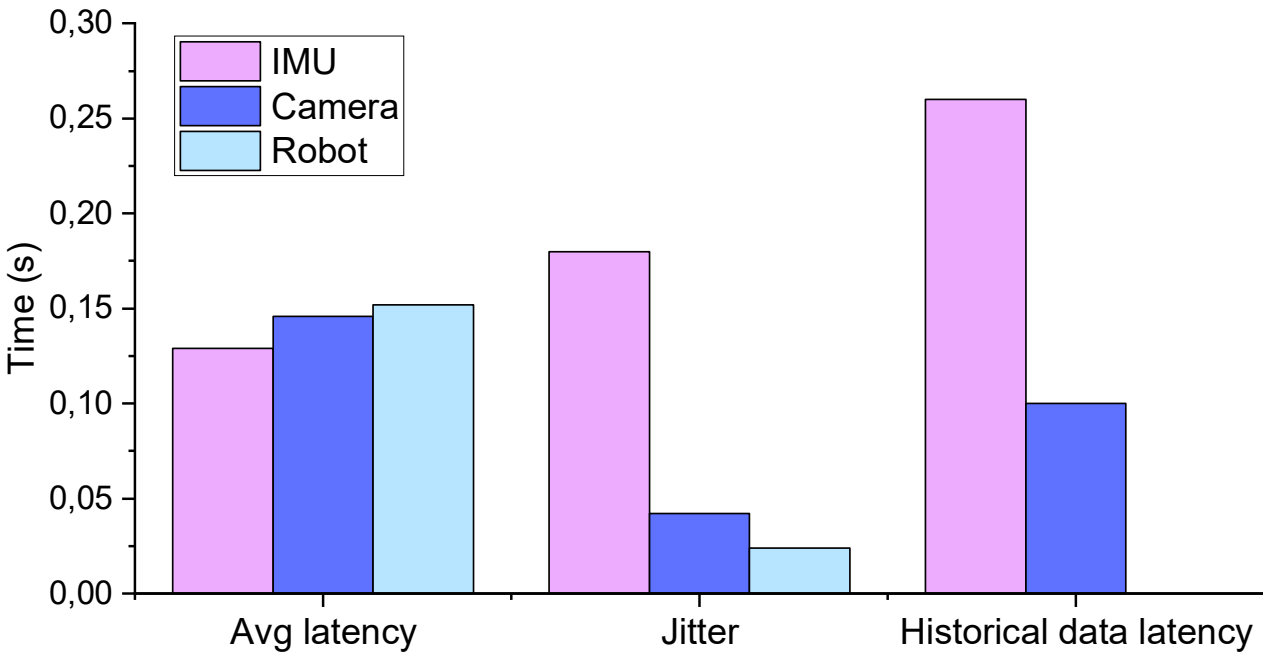

*Fig. 3 IoRT modules metrics comparison in simulated scenario*

Fig. 3 shows a comparison between results obtained for the three simulated devices. The system exhibited 0% packet loss, ensuring reliable data transmission. The Security Adapter's CPU utilization remained consistently below 1% on average, with occasional peaks not exceeding 7%. For the second phase, the platform was subjected to stress testing with a higher data volume to evaluate scalability, authentication, and stability. In the incremental workload tests conducted over a 10-second period, the system initially demonstrated a throughput of 60 requests per second (req/s) with no packet loss, for fewer than 1000 total requests.

As the number of requests increased, the platform was able to sustain a peak throughput of 285 req/s with minimal packet loss (<0.5%) up to 4000 total requests.

However, when the total request count surpassed 6000, a significant packet loss between 70% and 90% was observed, as illustrated in Fig. 4.

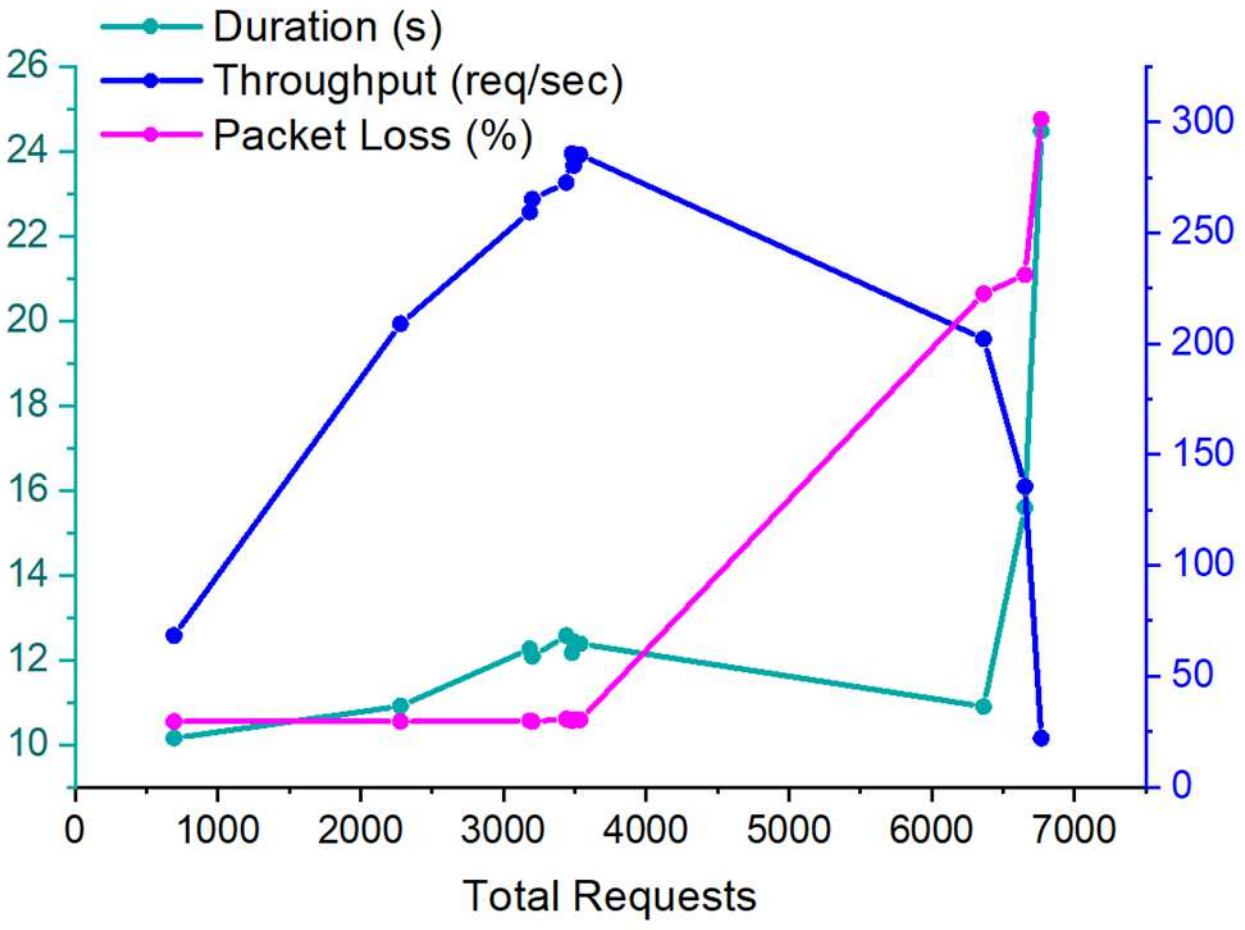

*Fig. 4 IoRT modules metrics comparison in simulated scenario*

The authentication latency for 50 authentication requests processed within 10 seconds was 0.20 s ± 0.18 s. Additionally, over a test duration of 750 s, data was sent to the platform to assess the impact of Keycloak authentication token processing on performance and to monitor token expiration and refresh latency. A total of 48 tokens expired and 48 tokens were refreshed. The average latency for 720 requests (robot payload) was 0.12 s ± 0.03 s.

### *D. Discussion*

The pre-validation tests on the proposed FIWARE-based IoRT platform provided an initial assessment of its capabilities under both simulated real-world conditions and stress testing. The results highlight strengths and areas for improvement, supporting an optimistic outlook for its deployment. Furthermore, the creation and use of subscriptions with simulated entities during the tests demonstrated the platform's potential to easily accommodate new subscriptions in a seamless and efficient manner. This flexibility underscores the system's scalability and readiness for integration with additional devices and healthcare applications in future deployments.

#### *1) Performance and Real-Time Usability*

Latency for data transmission and historical retrieval remained low, ensuring an efficient clinical tool for caregivers and clinicians. All transmitted data was accessible on the platform within seconds, aligning with standard page refresh rates. While no directly comparable benchmark integrating both IoT and robotics was found in literature, an extensive review suggests acceptable thresholds for real-time rehabilitation applications, including latency (<0.25 s), jitter (<0.025 s), and packet loss (<0.5%) [17]. The platform's results fall within these limits, confirming its suitability for real-time healthcare applications.

#### *2) Scalability and System Load Handling*

The platform performed effectively under moderate loads but exhibited scalability limitations in high-demand scenarios. It sustained a peak throughput of 285 requests per second with minimal packet loss (<0.5%) up to 4000 total requests. However, beyond 6000 requests, packet loss sharply increased to 70-90%, indicating bottlenecks. A WebSocket-based data transmission approach, already used for robot command handling, could mitigate this issue by replacing REST API calls, as supported by Orion Context Broker with NGSI subscription.

Additionally, efforts are underway to migrate from Docker to Kubernetes, improving system stability, availability, and resource management under high-load conditions.

#### *3) Security and Authentication Performance*

The security framework incorporates TLS encryption, pseudonymization of transmitted features, and role-based access control to ensure data protection. Authentication tests confirmed that the Keycloak-based identity and access management system provides secure user authentication with minimal performance impact (latency of 0.2 s ± 0.18 s) and a 100% token refresh success rate. This multi-layered security strategy maintains system integrity while ensuring seamless user access management.

## IV. CONCLUSION

This paper presented a FIWARE-based Internet of Robotic Things (IoRT) platform designed to address key challenges in remote patient monitoring, including interoperability, real-time data processing, and data security. Simulated evaluations demonstrated low latency, high reliability, and efficient data handling under moderate loads, though scalability issues emerged under high workloads. Stress testing identified potential bottlenecks, highlighting the need for further optimization of request handling and resource allocation. Future work will focus on enhancing scalability through Kubernetes deployment and AI-driven predictive analytics, with real-world pilot studies planned to assess clinical impact and long-term usability.

## REFERENCES

[1] L. Cheslow et al., “Biomarkers for Managing Neurodegenerative Diseases,” Apr. 01, 2024, *Multidisciplinary Digital Publishing Institute (MDPI)*. doi: 10.3390/biom14040398.

[2] E. Rovini et al., “Automated Systems Based on Wearable Sensors for the Management of Parkinson’s Disease at Home: A Systematic Review,” 2019. doi: 10.1089/tmj.2018.0035.

[3] M. Sandhu et al, “Internet of robotic things for independent living: Critical analysis and future directions,” 2024. doi: 10.1016/j.iot.2024.101120.

[4] A. Kumar et al., “Internet of robotic things: Design and develop the quality of service framework for the healthcare sector using CoAP,” *IAES International Journal of Robotics and Automation (IJRA)*, vol. 10, no. 4, 2021, doi: 10.11591/ijra.v10i4.pp289-295.

[5] S. Khan et al., “Digital-Twins-Based Internet of Robotic Things for Remote Health Monitoring of COVID-19 Patients,” *IEEE Internet Things J*, vol. 10, no. 18, pp. 16087–16098, Sep. 2023, doi: 10.1109/JIOT.2023.3267171.

[6] T. Perumal et al., “Internet of Things Centric-Based Multiactivity Recognition in Smart Home Environment,” *IEEE Internet Things J*, vol. 10, no. 2, pp. 1724–1732, Jan. 2023, doi: 10.1109/JIOT.2022.3209970.

[7] D. Zhang et al., “IoHRT: An Open-Source Unified Framework Towards the Internet of Humans and Robotic Things with Cloud Computing for Home-Care Applications,” Mar. 2023, http://arxiv.org/abs/2303.03560

[8] Remya.S.P., “Internet of Things in Healthcare: Applications, Benefits and Challenges,” JETIR, Kerala, May 2021, www.jetir.orgd560

[9] O. Vermesan *et al.*, “Internet of Robotic Things Intelligent Connectivity and Platforms,” *Front Robot AI*, vol. 7, Sep. 2020, doi: 10.3389/frobt.2020.00104.

[10] A. Qayyum et al., “Collaborative Federated Learning for Healthcare: Multi-Modal COVID-19 Diagnosis at the Edge,” *IEEE Open Journal of the Computer Society*, vol. 3, pp. 172–184, 2022, doi: 10.1109/OJCS.2022.3206407.

[11] A. Alabdulatif, et al., “Secure Edge of Things for Smart Healthcare Surveillance Framework,” *IEEE Access*, vol. 7, pp. 31010–31021, 2019, doi: 10.1109/ACCESS.2019.2899323.

[12] G. D’Onofrio *et al.*, “Pilots for healthy and active ageing (PHArA-ON) project: Definition of new technological solutions for older people in italian pilot sites based on elicited user needs,” *Sensors*, vol. 22, no. 1, 2022, doi: 10.3390/s22010163.

[13] L. Fiorini *et al.*, “Evaluating Telepresence Robot for Supporting Formal and Informal Caregivers in the Care Support Service: A Six-Month Case Study,” in *Lecture Notes in Computer*, 2024. doi: 10.1007/978-981-99-8718-4_24.

[14] E. Rovini et al., “A wearable system to objectify assessment of motor tasks for supporting parkinson’s disease diagnosis,” *Sensors (Switzerland)*, vol. 20, no. 9, May 2020, doi: 10.3390/s20092630.

[15] L. Fiorini et al., “Living with a Telepresence Robot: Results from a Field-Trial,” *IEEE Robot Autom Lett*, vol. 7, no. 2, 2022, doi: 10.1109/LRA.2022.3155237.

[16] O. Nocentini et al., “Towards the Development of Human Action Recognition and Monitoring System for Rehabilitation Purposes: A Feasibility Study,” in *Ambient Assisted Living (ForItAAL 2023)*, Springer, Cham, 2024, pp. 1–10. doi: 10.1007/978-3-031-63913-5_1.

[17] H. N. Qureshi et al., “Communication Requirements in 5G-Enabled Healthcare Applications: Review and Considerations,” 2022. doi: 10.3390/healthcare10020293.